\pdfoutput=1
\documentclass[letterpaper,10pt,journal,twoside]{IEEEtran}
\usepackage[T1]{fontenc}
\usepackage{textcomp}
\usepackage{amsmath,amssymb,bm,booktabs,multirow,graphicx,xcolor,cite,url,array}
\usepackage{tikz}
\usetikzlibrary{arrows.meta,positioning,fit,calc,backgrounds,shapes.geometric}
\usepackage[hidelinks]{hyperref}
\graphicspath{{figures/}}
\newcommand{\R}{\mathbf{R}}
\newcommand{\V}{\mathbf{V}}
\newcommand{\J}{\mathbf{J}}
\newcommand{\p}{\mathbf{p}}
\newcommand{\bt}{\bar{\mathbf{t}}}
\newcommand{\om}{\bm{\omega}}
\newcommand{\ka}{\bm{\kappa}}
\newcommand{\La}{\bm{\Lambda}}
\newcommand{\T}{^{\!\top}}
\newcommand{\Log}{\operatorname{Log}}
\newcommand{\Exp}{\operatorname{Exp}}
\newcommand{\med}{\operatorname{med}}
\definecolor{cnet}{HTML}{1B6EC2}
\definecolor{cgeo}{HTML}{E66101}
\definecolor{cjoint}{HTML}{009E73}
\definecolor{cgain}{HTML}{7B3294}
\definecolor{cbg}{HTML}{F7F9FC}
\definecolor{cbd}{HTML}{CFD7E3}
\AtBeginDocument{\setlength{\abovedisplayskip}{4.8pt plus 1.2pt minus 1.2pt}\setlength{\belowdisplayskip}{4.8pt plus 1.2pt minus 1.2pt}}
\begin{document}
\bstctlcite{BSTcontrol}

\title{CRISP-SLAM: Calibration-Free Rotation-Consistent Feed-Forward-Guided Monocular SLAM for Kilometer-Scale Driving}
\author{Guoqing~Chen, Lingtong~Zhong, Long~Zhuang, and Binbin~Li%
\thanks{Guoqing Chen is with the School of Instrument Science and Engineering, Southeast University, Nanjing 210096, China (e-mail: 230258529@seu.edu.cn).}}
\markboth{Preprint}{CRISP-SLAM: Calibration-Free Rotation-Consistent Monocular SLAM}
\maketitle

\begin{abstract}
Feed-forward visual geometry foundation models enable monocular localization without camera calibration, yet still accumulate substantial trajectory drift over kilometer-scale driving routes. Across large-scale driving scenarios, orientation errors dominate this drift and contain a systematic rotational bias whereby predicted turns consistently under- or over-shoot true heading changes. Multi-view geometric estimation exhibits negligible bias under accurate intrinsics, but camera intrinsics are unknown and dense moving traffic severely degrades epipolar estimation. This paper presents CRISP-SLAM, a calibration-free, rotation-consistent monocular SLAM framework that constrains feed-forward visual geometry priors with multi-view geometric observations. Network depth first filters moving-vehicle tracks that violate static-scene parallax; dense geometric, static geometric, and neural rotation streams are then fused via median consensus to suppress traffic-induced outliers. A unified factor graph jointly optimizes keyframe poses, metric scales, shared camera intrinsics, and systematic network rotation bias. Because focal-length error and systematic rotational bias are locally coupled under planar motion, camera intrinsics are refined only when loop closures provide sufficient global geometric information. Evaluated across about 160\,km of public benchmarks and real-world driving routes without prior calibration, CRISP-SLAM surpasses state-of-the-art geometric and feed-forward SLAM methods, reaching 2.17\,m mean RMSE on KITTI and 8.62\,m on KITTI-360---69\% and 74\% lower than the strongest competing baselines---while reducing geometric-mean error by 54\% over the strongest baseline on 11 real-world driving routes.
\end{abstract}

\section{Introduction}\label{sec:intro}
\IEEEPARstart{S}{imultaneous} Localization and Mapping and large-scale visual localization are foundational to autonomous driving and mobile robotics. Optimization-based multi-view geometric methods \cite{orbslam3,ldso} and learning-enhanced SLAM systems \cite{dpvslam} achieve strong accuracy under calibrated camera setups, yet depend heavily on pre-calibrated intrinsics and remain prone to feature tracking failure and localization breakdown under high-speed large-parallax motion, weak motorway textures, and dense moving traffic. Recently, feed-forward visual geometry foundation models such as VGGT \cite{vggt} and the $\pi$ family \cite{pi3,pi4} have progressed rapidly by directly regressing camera poses, depth, and viewing rays from uncalibrated image windows. Combined with submap alignment, loop closure, and online adaptation \cite{vggtslam,vggtslam2,vggtlong,vggtlongpp}, these frameworks open a promising path toward large-scale localization from uncalibrated monocular video alone.\looseness=-1

\begin{figure}[t]
\centering
\includegraphics[width=\columnwidth]{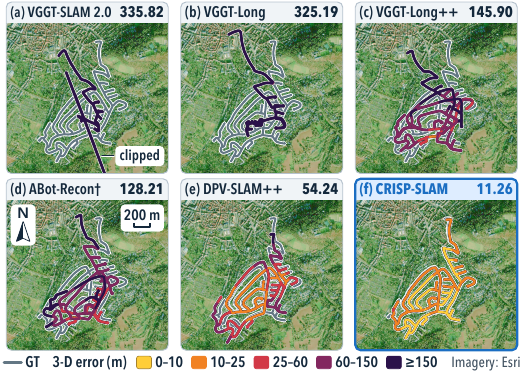}
\caption{KITTI-360~02 (11.6\,km) on satellite map, colored by 3-D error after $\mathrm{Sim}(3)$ alignment. Numbers: RMSE (m). $\dagger$: trained on KITTI-360.}
\label{fig:teaser}
\end{figure}

Nevertheless, kilometer-scale driving localization with feed-forward models still faces three fundamental challenges. First, even after submap stitching and backend optimization, within-window orientation predictions retain persistent rotational error containing a systematic bias that consistently under- or over-estimates turns. Unlike zero-mean random noise that averages out across redundant observations, this systematic bias accumulates coherently across successive turns, causing severe global trajectory distortion over kilometer-scale drives, as illustrated in Fig.~\ref{fig:teaser}. Second, although multi-view epipolar geometry with accurate intrinsics provides nearly bias-free orientation constraints, it degrades severely in dense road traffic: surrounding vehicles traveling alongside the ego-car at comparable speeds occupy large portions of the forward field of view with coherent optical flow, satisfying an alternative rigid-body epipolar geometry so that multi-view geometric estimators frequently lock onto moving traffic and incur abrupt rotational outliers. Third, multi-view geometry relies on accurate camera intrinsics, and a focal-length error likewise produces an angular bias proportional to each turn. Locally, focal-length error and systematic neural rotation bias are therefore indistinguishable; refining intrinsics without sufficient global geometric constraints causes focal length to absorb the neural bias and drift.\looseness=-1

\begin{figure*}[t]
\centering
\includegraphics[width=\textwidth]{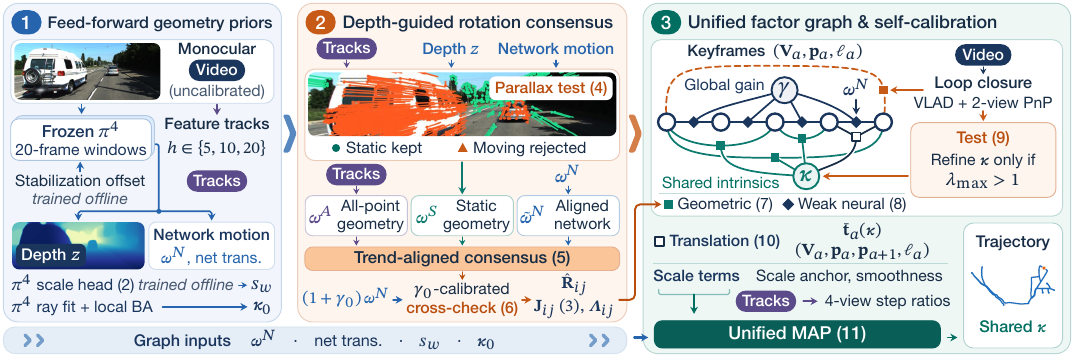}
\caption{Overview of CRISP-SLAM. Numbers in parentheses refer to equations.}
\label{fig:pipeline}
\end{figure*}

To address these challenges, this paper introduces CRISP-SLAM, a calibration-free monocular driving SLAM framework that integrates feed-forward visual geometry priors with depth-guided multi-view geometry and joint intrinsic--bias optimization, as outlined in Fig.~\ref{fig:pipeline}. The main contributions of this work are summarized as follows:\looseness=-1
\begin{enumerate}
\item We formulate the systematic rotational bias of feed-forward visual geometry in driving scenes, establishing its turn-proportional drift accumulation law and statistical complementarity with multi-view geometry.
\item We design a label-free, traffic-robust rotation module that combines depth-guided static parallax filtering with three-stream rotation consensus.
\item We build a unified factor graph over trajectory, camera intrinsics, and network rotational bias, analyzing focal--bias coupling under planar motion and refining intrinsics only when loop closures supply sufficient global information.
\item We evaluate CRISP-SLAM with a single fixed parameter set across about 160\,km of public benchmarks and real-world driving routes, outperforming both calibrated geometric and uncalibrated feed-forward baselines.
\end{enumerate}

\section{Related Work}\label{sec:related}
\subsection{Monocular Visual SLAM and Self-Calibration}
Sparse and direct monocular SLAM frameworks such as ORB-SLAM3 \cite{orbslam3} and LDSO \cite{ldso} optimize multi-view geometric residuals with high accuracy on calibrated data, yet remain vulnerable to poor initialization, weak motorway textures, and long-range scale drift \cite{strasdat}. Learned pipelines such as DROID-SLAM \cite{droid}, DPVO \cite{dpvo}, and DPV-SLAM++ \cite{dpvslam} strengthen correspondence robustness, but still require pre-calibrated intrinsics and drift over long highway drives. Prior self-calibration methods jointly estimate intrinsics via factor graphs \cite{kummerle}, information-based updates \cite{maye,megasam}, learned bundle adjustment \cite{droidcalib}, or panoramic loop closures \cite{szeliski}, yet all assume unbiased geometric observations and break down when coupled with systematically biased neural rotation priors.\looseness=-1

\subsection{Feed-Forward Visual Geometry for Long-Sequence SLAM}
Feed-forward foundation models including VGGT \cite{vggt}, $\pi^3$ \cite{pi3}, and $\pi^4$ \cite{pi4} regress uncalibrated poses, depth, and viewing rays directly from image windows. Long-sequence extensions connect local windows via $\mathrm{SL}(4)$ alignment \cite{vggtslam}, overlap intrinsics \cite{vggtslam2}, $\mathrm{Sim}(3)$ graphs \cite{vggtlong}, metric depth with local optimization \cite{metrictrail}, motion-aware partitioning \cite{vggtmotion}, streaming local context \cite{abot}, test-time adaptation \cite{vggtlongpp}, ray-based backends \cite{mast3rslam}, persistent intrinsic factors \cite{f2slam}, or an auxiliary camera with fixed baseline \cite{calm}. However, these systems either require auxiliary hardware or ignore the systematic rotational bias that accumulates coherently over kilometer-scale turns, leaving tens to hundreds of meters of trajectory drift on long driving routes.\looseness=-1

\subsection{Dynamic-Scene Robustness and Scale Consistency}
Multi-view rotation fusion is commonly formulated as robust rotation averaging \cite{irls}, yet vehicles moving parallel to the ego-car introduce rigid two-view epipolar ambiguity \cite{yang2021rigidmask} that can dominate optimization and corrupt heading estimates. Existing dynamic SLAM pipelines rely on semantic segmentation \cite{dynaslam} or dedicated learned motion masks \cite{megasam,pi3mos}, adding domain-sensitive models that degrade under unseen traffic patterns. Similarly, long-range monocular scale stability typically depends on frequent loop closures \cite{strasdat} or monocular metric depth priors \cite{metrictrail}, which struggle to suppress scale drift along extended open-loop highways.\looseness=-1

\section{Methodology}\label{sec:method}
\subsection{System Overview and Systematic Rotational Bias}\label{sec:overview}
Given an uncalibrated monocular driving video, CRISP-SLAM jointly estimates camera-to-world keyframe orientations $\V_a\in\mathrm{SO}(3)$, camera centers $\p_a\in\mathbb{R}^3$, per-step log-scale corrections $\ell_a\in\mathbb{R}$, shared camera intrinsics $\ka=(f,c_x,c_y,k_1,k_2)$, and a global network rotation gain $\gamma$. Keyframes are sampled every five frames, and one fixed parameter set is used across all datasets.

Let $\om^{N}\in\mathbb{R}^3$ denote the relative rotation vector between two keyframes predicted by the feed-forward front end in Section~\ref{sec:prior}, and $\om^{*}$ the corresponding true rotation. Across kilometer-scale driving routes, neural orientation estimates exhibit a persistent systematic rotational gain
\begin{equation}
\om^{*}\approx (1+\gamma^{*})\,\om^{N},
\label{eq:gain_model}
\end{equation}
where a positive $\gamma^{*}$ indicates systematic under-turning. Empirically, $\gamma^{*}$ varies by only $1.2$ percentage points on average between the two halves of a drive split by accumulated turning, making a single video-wide scalar $\gamma$ an accurate first-order parameterization. Denoting by $\Theta(s)$ the true heading change accumulated up to traveled distance $s$, zero-mean turn noise averages down across redundant edges and grows slowly, whereas a systematic gain $\gamma$ induces heading error $\phi(s)\approx -\gamma\,\Theta(s)$ and large-scale position drift up to $|\gamma|\int_0^L|\Theta(s)|\,ds$. This drift remains modest on straight roads but grows linearly with distance after a net turn.

Fig.~\ref{fig:traffic}(c) illustrates this law on KITTI-360~06, where bands mark left and right turns and the dashed line is the error predicted from turning. The network heading error changes mainly in turns, stays nearly constant on straight roads, and reaches about $-75^\circ$. Substituting the self-estimated $\gamma=0.091$ and the true heading change $\Theta$ into $\phi=-\gamma\,\Theta/(1+\gamma)$ from \eqref{eq:gain_model} explains 96\% of the error variance. Because the error follows the net turn, left and right turns cancel and the curve is not monotonic. By contrast, the heading errors of the static geometric rotation $\om^{S}$ of Section~\ref{sec:rot} and of the final trajectory stay within $4^\circ$ throughout.

Multi-view geometric orientation estimation exhibits complementary statistical behavior. Fig.~\ref{fig:traffic}(d) compares 19 routes with ground-truth orientation: the mean absolute gain error of the network is $2.82\%$ on KITTI and $8.55\%$ on KITTI-360, whereas under self-calibrated intrinsics $\ka_0$ that of $\om^{S}$ is $0.54\%$ and $0.26\%$. Individual geometric streams remain vulnerable to abrupt heading spikes of about $15$--$60^\circ$ under adverse traffic or depth conditions (Fig.~\ref{fig:traffic}(e)--(g)), whereas the network stays smooth across these segments. CRISP-SLAM combines these complementary cues through the three-stage pipeline in Fig.~\ref{fig:pipeline}: a frozen backbone first produces feed-forward geometry priors, depth-guided three-stream rotation consensus then suppresses traffic-induced spikes, and a unified factor graph jointly optimizes trajectory, shared intrinsics, and network gain.

\subsection{Feed-Forward Geometry Priors}\label{sec:prior}
A frozen $\pi^4$ backbone \cite{pi4} processes 20-frame sliding windows with stride 17 to regress per-window relative poses, depth maps, viewing rays, and metric scales $s_w$. Each frame-to-frame transition is taken from its most central window without explicit submap registration. Two lightweight auxiliary modules are trained offline on external driving data.

First, to maintain window-to-window scale continuity across varying fields of view, the metric scale head is fine-tuned on 180 nuScenes scenes \cite{nuscenes} rendered at three fields of view. Denoting the log-scale error of window $w$ in view $v$ by $e_{v,w}$ and the Huber penalty by $\rho$, training minimizes
\begin{equation}
\mathcal L_s=0.7\,\big\langle\rho(e_{v,w}-\bar e_{v})\big\rangle+0.3\,\big\langle\rho(e_{v,w}-\bar e)\big\rangle,
\label{eq:scale}
\end{equation}
where $\bar e_v$ and $\bar e$ are means over one view and over all windows of a training clip, enforcing both within-view and cross-view scale consistency. Normalized intrinsics condition the head so metric scales can be interpolated smoothly once $\ka$ is estimated. Second, to prevent sudden translation collapse under high-speed motorway motion with small frame overlap, a lightweight additive offset for the network's register tokens is learned offline and evaluated at a fixed reference focal length, stabilizing high-speed motion estimation at zero runtime overhead.

To initialize shared intrinsics $\ka_0$, a pinhole model is first fitted to the backbone's predicted viewing rays and refined via local bundle adjustment over informative high-turn clips across the drive, or over the initial startup frames during online operation.

\subsection{Depth-Guided Rotation Consensus}\label{sec:rot}
Shi--Tomasi corners detected in keyframe $i$ are tracked across multi-gap intervals $h\in\{5,10,20\}$ to keyframe $j=i+h$. Five-point relative pose estimation followed by robust Sampson refinement yields the geometric rotation $\hat\R_{ij}\in\mathrm{SO}(3)$, its orientation information matrix $\La_{ij}=\mathbf H_{RR}$ obtained after Schur elimination of translation, and its first-order Jacobian with respect to intrinsics,
\begin{equation}
\hat\R_{ij}(\ka)\approx\hat\R_{ij}\Exp(\J_{ij}\,\delta\ka),\quad \J_{ij}=-\mathbf H_{RR}^{-1}\mathbf H_{R\kappa},
\label{eq:sens}
\end{equation}
enabling fast analytic refinement of $\ka$ in the backend factor graph without revisiting raw image correspondences.\looseness=-1

\begin{figure*}[t]
\centering
\includegraphics[width=\textwidth]{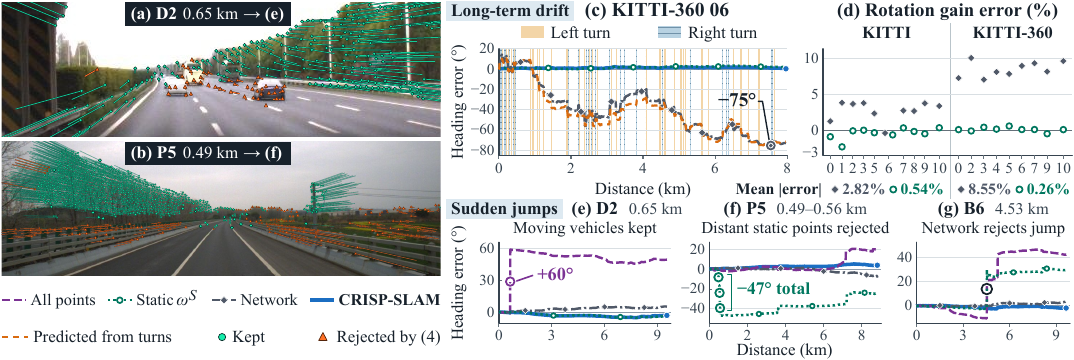}
\caption{Complementary errors of network and geometric rotations. (a)--(b) Depth-parallax test \eqref{eq:static}. (c) Heading error accumulating with turns. (d) Rotation gain error on 19 routes. (e)--(g) Three kinds of jumps.}
\label{fig:traffic}
\end{figure*}

\emph{Static-scene parallax verification.} Vehicles moving alongside the ego-car satisfy an alternative rigid epipolar constraint that two-view geometry alone cannot disambiguate \cite{yang2021rigidmask}. We resolve this ambiguity directly from network depth without semantic segmentation. For each tracked point with predicted depth $z$, its measured translational parallax $\mathbf m$ is projected onto the static parallax $\mathbf e$ expected at depth $z$ under network motion. Defining the parallax ratio $r=\mathbf m\T\mathbf e/\|\mathbf e\|^{2}$, a track is rejected as dynamic whenever
\begin{equation}
|r-1|>3\sqrt{\sigma_z^2+(\beta z)^2+(\sigma_p/\|\mathbf e\|)^2},
\label{eq:static}
\end{equation}
where $\sigma_z$, $\beta$, and $\sigma_p$ denote relative depth noise, range-dependent depth uncertainty, and tracking noise, respectively. Invalid depths are discarded, and larger deviations are permitted at low parallax. Fig.~\ref{fig:traffic}(a)--(b) and (e)--(g) illustrate this complementarity: while \eqref{eq:static} removes moving-vehicle tracks on route~D2, misestimated background depth on route~P5 or dense motorway traffic on route~B6 can still degrade individual geometric streams, motivating three-stream fusion.

\emph{Three-stream rotation consensus.} For every pair $(i,j)$, we form three axis-angle rotation streams: dense geometric $\om^{A}$ from all tracked points, static geometric $\om^{S}$ from tracks passing \eqref{eq:static}, and aligned neural rotation $\tilde\om^{N}$ obtained by calibrating $\om^{N}$ per gap against consistent geometric pairs. Letting $\mathcal S[\cdot]$ denote a centered 21-pair running median, we transfer the low-bias trend of $\om^{S}$ onto $\om^{A}$ and $\tilde\om^{N}$ before component-wise median fusion:
\begin{equation}
\hat\om=\med\!\big(\om^{S},\;\om^{A}+\mathcal S[\om^{S}-\om^{A}],\;\tilde\om^{N}+\mathcal S[\om^{S}-\tilde\om^{N}]\big).
\label{eq:consensus}
\end{equation}
The fused rotation $\hat\R_{ij}=\Exp(\hat\om)$ enters \eqref{eq:geo} paired with the Jacobian $\J_{ij}$ and information matrix $\La_{ij}$ of the closest geometric stream, preserving the minimal long-term bias of $\om^{S}$ while eliminating isolated spikes from any single stream. Finally, a preliminary yaw gain $\gamma_0$ is robustly estimated on short-gap turning pairs, and any consensus edge is discarded when
\begin{equation}
\|\hat\om-(1+\gamma_0)\om^{N}\|>\tau_h+\alpha\,\|(1+\gamma_0)\om^{N}\|,
\label{eq:crosscheck}
\end{equation}
where $\tau_h$ is a gap-dependent angle tolerance and $\alpha$ is a relative turning margin. Compensating for $\gamma_0$ prevents systematic neural bias from discarding valid geometric turns.\looseness=-1

\subsection{Unified Factor Graph and Observability Analysis}\label{sec:graph}
The backend factor graph jointly optimizes keyframe orientations $\V_a$, positions $\p_a$, per-step log-scales $\ell_a$, shared intrinsics $\ka=\ka_0+\delta\ka$, and global network gain $\gamma$. Writing $\R_{ij}(\V)=\V_j\T\V_i$, the geometric and neural rotation residuals are
\begin{align}
\mathbf e^{\mathrm{geo}}_{ij}&=\Log\big(\R_{ij}(\V)\T\hat\R_{ij}\big)+\J_{ij}\,\delta\ka,\label{eq:geo}\\
\mathbf e^{\mathrm{net}}_{a}&=\Log\big(\R_{a,a+1}(\V)\T\Exp(\om^{N}_{a})\big)+\gamma\,\om^{N}_{a}.\label{eq:net}
\end{align}
Geometric covariances are empirically calibrated per gap, while weak neural rotation factors between adjacent keyframes preserve orientation continuity wherever geometric edges are rejected.

\emph{Focal--bias coupling and loop-closure observability.} Under planar motion, both a relative focal perturbation $\delta f/f$ and the neural gain $\gamma$ scale incremental turns proportionally. Along any open-loop trajectory, their marginal gradients remain collinear and the marginal Fisher information on $(\delta f/f,\gamma)$ stays rank one regardless of the number of turns; only a loop closure with nonzero net turn supplies an independent constraint and restores full rank two.

In the full 3-D graph, finite parallax and off-axis features provide only weak open-loop decoupling, leaving $f$ and $\gamma$ strongly correlated without loops. Therefore, $\gamma$ is always optimized jointly whenever $\ka$ is free so that focal-length updates do not absorb systematic neural bias, and intrinsic refinement is activated only when loop closures supply sufficient global information. Let $\mathcal I$ and $\mathcal I_0$ denote the Schur-complement marginal information matrices on $\ka$ with and without loop factors, and let $\mathbf D=\operatorname{diag}(\sigma_f,\sigma_{c_x},\sigma_{c_y},\sigma_{k_1},\sigma_{k_2})$ hold the prior standard deviations on $(f,c_x,c_y,k_1,k_2)$. Intrinsic refinement is enabled if and only if
\begin{equation}
\lambda_{\max}\big(\mathbf D(\mathcal I-\mathcal I_{0})\mathbf D\big)>1,
\label{eq:obs}
\end{equation}
ensuring that loop closures outweigh the prior along at least one intrinsic direction; otherwise $\ka$ stays anchored at $\ka_0$.

\emph{Scale coupling and joint optimization.} Chaining scaled network translations along current orientations defines the metric step $\bt_a(\ka)$ and translation residual
\begin{equation}
\mathbf e^{\mathrm{t}}_{a}=\V_a\T(\p_{a+1}-\p_a)-e^{\ell_a}\,\bt_a(\ka).
\label{eq:trans}
\end{equation}
Per-window mean log-scales are anchored to the metric scale head while adjacent log-scales obey intra- and cross-window smoothness priors. To propagate relative scale directly from image geometry rather than window overlaps alone, local four-view bundle adjustments supply multi-gap step-length ratio constraints on $\ell_a$. Visual loop candidates are retrieved via RootSIFT VLAD \cite{vlad} and geometrically verified with two-view PnP. The backend minimizes the unified Cauchy-robust MAP objective via sparse Gauss--Newton optimization:
\begin{equation}
\begin{aligned}
\min_{\V,\p,\ell,\ka,\gamma}\;&\sum_{ij}\rho_{\mathrm{C}}\!\big(\|\mathbf e^{\mathrm{geo}}_{ij}\|_{\La_{ij}}^2\big)
+\sum_a\rho_{\mathrm{C}}\!\big(\|\mathbf e^{\mathrm{net}}_a\|_{\Sigma_N^{-1}}^2\big)\\[-2pt]
&+\sum_a\rho_{\mathrm{C}}\!\big(\|\mathbf e^{\mathrm{t}}_a\|_{\Sigma_t^{-1}}^2\big)
+\mathcal E_{\mathrm{sc,lp,pr}},
\end{aligned}
\label{eq:map}
\end{equation}
where $\mathcal E_{\mathrm{sc,lp,pr}}$ gathers the scale-anchor, smoothness, four-view step-ratio, loop-closure, and prior terms.

\emph{Online operation.} The same estimator supports asynchronous online operation on live video streams. After initializing intrinsics from the startup frames, the front end propagates live camera poses from the latest back-end estimate at every window stride, while a parallel back-end thread periodically refreshes self-calibration and re-solves \eqref{eq:map} over accumulated observations, aligning each update smoothly via a similarity transform. A final global optimization upon completion produces the globally consistent trajectory.

\begin{table*}[t]
\centering
\caption{Position RMSE (m) After $\mathrm{Sim}(3)$ Alignment. Online: Live Poses at 10\,Hz Input; Other Rows: Final Trajectories. $\times$: Tracking Failure. $\dagger$: Completed Sequences Only. $\ddagger$: Trained on KITTI-360. Bold: Best; Underlined: Second ($\dagger$, $\ddagger$ Not Ranked).}
\label{tab:public}
\footnotesize
\setlength{\tabcolsep}{3.6pt}
\renewcommand{\arraystretch}{.76}
\begin{tabular}{llrrrrrrrrrrrr}
\toprule
\textbf{KITTI}, \emph{without loop closure} & Calib. & 00 & 01 & 02 & 03 & 04 & 05 & 06 & 07 & 08 & 09 & 10 & Mean\\
\midrule
ORB-SLAM3 \cite{orbslam3} & yes & 76.91 & 478.11 & \underline{25.51} & \underline{0.91} & 0.94 & 39.68 & 49.53 & 16.75 & 57.12 & 45.82 & \underline{7.10} & 72.58\\
DPVO \cite{dpvo} & yes & 113.27 & \underline{11.50} & 116.98 & 2.25 & \underline{0.93} & 57.42 & 56.03 & 18.90 & 108.97 & 75.03 & 13.26 & 52.23\\
ABot-Recon \cite{abot} & no & \underline{22.45} & 21.52 & 70.01 & 4.38 & 2.89 & \underline{13.32} & \underline{12.11} & \textbf{1.94} & \underline{22.32} & \underline{14.06} & 16.22 & \underline{18.29}\\
CRISP-SLAM, online, loops off & no & \textbf{10.87} & \textbf{7.62} & \textbf{9.46} & \textbf{0.78} & \textbf{0.68} & \textbf{4.75} & \textbf{8.01} & \underline{2.65} & \textbf{5.89} & \textbf{7.54} & \textbf{2.04} & \textbf{5.48}\\
\midrule
\emph{With loop closure}\\
LDSO \cite{ldso} & yes & 10.47 & $\times$ & 22.57 & 2.04 & \underline{0.73} & 5.41 & 12.67 & 1.73 & 117.75 & 70.55 & 14.73 & 25.86$^{\dagger}$\\
DROID-SLAM \cite{droid} & yes & 109.31 & 82.10 & 117.32 & 2.21 & 1.33 & 61.16 & 48.45 & 22.06 & 90.32 & 78.41 & 16.41 & 57.19\\
DPV-SLAM++ \cite{dpvslam} & yes & 8.85 & \underline{12.80} & 36.31 & 2.28 & 0.94 & 6.09 & 11.56 & 1.78 & 109.19 & 74.74 & 13.35 & 25.26\\
ORB-SLAM3 \cite{orbslam3} & yes & 13.05 & $\times$ & 26.82 & \underline{1.33} & 1.61 & 6.07 & 14.53 & 2.81 & 56.05 & 19.85 & 6.38 & 14.85$^{\dagger}$\\
VGGT-Long \cite{vggtlong} & no & 10.80 & 65.82 & 55.77 & 5.58 & 3.94 & 10.14 & 6.98 & 2.83 & 57.46 & 31.12 & 22.10 & 24.78\\
VGGT-SLAM 2.0 \cite{vggtslam2} & no & 105.80 & 152.29 & 137.90 & 13.17 & 2.91 & 10.42 & 32.79 & 17.61 & 76.52 & 28.34 & 24.18 & 54.72\\
ABot-Recon \cite{abot} & no & 11.64 & 21.52 & 39.66 & 4.38 & 2.89 & 5.88 & 8.63 & 1.64 & 22.32 & 13.97 & 16.22 & 13.52\\
VGGT-Long++ \cite{vggtlongpp} & no & \underline{2.90} & 16.79 & \underline{14.86} & 4.78 & 2.08 & \underline{2.45} & \underline{1.50} & \underline{1.39} & \underline{18.31} & \underline{9.21} & \underline{3.99} & \underline{7.11}\\
CRISP-SLAM, final, loops on & no & \textbf{1.31} & \textbf{5.51} & \textbf{4.73} & \textbf{0.75} & \textbf{0.45} & \textbf{1.15} & \textbf{0.50} & \textbf{0.83} & \textbf{5.35} & \textbf{1.44} & \textbf{1.88} & \textbf{2.17}\\
\midrule
\textbf{KITTI-360}, \emph{without loop closure} & & 00 & 02 & 03 & 04 & 05 & 06 & 07 & 09 & 10 & & & Mean\\
\midrule
ORB-SLAM3 \cite{orbslam3} & yes & 137.88 & 222.56 & 34.42 & $\times$ & $\times$ & $\times$ & $\times$ & $\times$ & 245.80 & & & 160.16$^{\dagger}$\\
DPVO \cite{dpvo} & yes & \underline{41.40} & \underline{49.71} & \underline{3.24} & \underline{38.34} & \underline{30.86} & \underline{41.26} & \textbf{27.35} & \underline{86.37} & \underline{35.63} & & & \underline{39.35}\\
ABot-Recon \cite{abot}$^{\ddagger}$ & no & 134.69 & 132.78 & 10.94 & 77.60 & 80.59 & 103.17 & 110.58 & 190.48 & 44.14 & & & 98.33\\
CRISP-SLAM, online, loops off & no & \textbf{13.70} & \textbf{19.73} & \textbf{2.52} & \textbf{23.74} & \textbf{8.71} & \textbf{11.06} & \underline{39.99} & \textbf{25.39} & \textbf{16.23} & & & \textbf{17.90}\\
\midrule
\emph{With loop closure}\\
LDSO \cite{ldso} & yes & $\times$ & $\times$ & 3.78 & $\times$ & 140.55 & 245.20 & 125.02 & $\times$ & 44.95 & & & 111.90$^{\dagger}$\\
ORB-SLAM3 \cite{orbslam3} & yes & 80.03 & $\times$ & 20.22 & 139.20 & 43.90 & 65.21 & $\times$ & $\times$ & 145.75 & & & 82.39$^{\dagger}$\\
DPV-SLAM++ \cite{dpvslam} & yes & \underline{20.28} & \underline{54.24} & \underline{2.73} & 33.97 & \underline{25.89} & \underline{38.94} & \underline{24.99} & 17.05 & 85.02 & & & \underline{33.68}\\
VGGT-Long \cite{vggtlong} & no & 227.34 & 325.19 & 22.79 & 376.62 & 115.58 & 199.53 & 423.41 & 213.01 & 312.77 & & & 246.25\\
VGGT-SLAM 2.0 \cite{vggtslam2} & no & 105.18 & 335.82 & 55.97 & 875.14 & 253.24 & 285.47 & 332.40 & 169.42 & 258.07 & & & 296.74\\
ABot-Recon \cite{abot}$^{\ddagger}$ & no & 97.71 & 128.21 & 10.94 & 70.69 & 80.11 & 97.10 & 110.58 & 97.76 & 44.14 & & & 81.91\\
VGGT-Long++ \cite{vggtlongpp} & no & 25.61 & 145.90 & 8.26 & \underline{30.87} & 63.92 & 45.83 & 66.40 & \underline{8.58} & \underline{24.18} & & & 46.62\\
CRISP-SLAM, final, loops on & no & \textbf{3.82} & \textbf{11.26} & \textbf{1.72} & \textbf{14.01} & \textbf{6.38} & \textbf{4.07} & \textbf{18.95} & \textbf{3.13} & \textbf{14.20} & & & \textbf{8.62}\\
\bottomrule
\end{tabular}
\end{table*}

\section{Experiments}\label{sec:exp}
\subsection{Experimental Setup}
\begin{figure}[t]
\centering
\includegraphics[width=\columnwidth]{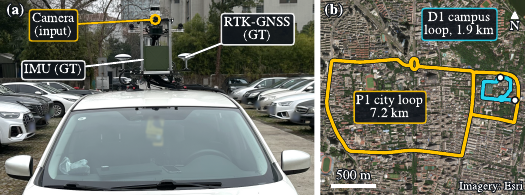}
\caption{(a) Data-collection platform. (b) Two representative self-collected driving segments.}
\label{fig:platform}
\end{figure}

\emph{Datasets and setup.} CRISP-SLAM is evaluated across four driving suites covering diverse urban, suburban, and highway environments: KITTI odometry \cite{kitti} with 11 sequences totaling 22\,km, KITTI-360 \cite{kitti360} with 9 sequences totaling 63\,km, VBR driving \cite{vbr} with 4 routes totaling 20\,km, and 11 real-world driving routes totaling 55\,km collected around Nanjing with a single forward-facing camera at $1280\times720$ resolution and 10\,Hz using the vehicle platform in Fig.~\ref{fig:platform}, spanning campus roads to 110\,km/h motorways, bringing the 35 evaluation sequences in Tables~\ref{tab:public} and \ref{tab:unseen} to about 160\,km. Ground truth for the self-collected routes is provided by an RTK-GNSS/INS system. The $\pi^4$ backbone uses official pretrained weights, and the two lightweight auxiliary modules are trained offline on external driving data. All benchmarks and real-world routes are evaluated with a single fixed parameter set.

\emph{Metrics and baselines.} Localization accuracy is measured by 3-D position RMSE after one global $\mathrm{Sim}(3)$ alignment per trajectory. Competing methods cover calibrated multi-view geometric and learned SLAM systems---ORB-SLAM3 \cite{orbslam3}, LDSO \cite{ldso}, DROID-SLAM \cite{droid}, DPVO \cite{dpvo}, and DPV-SLAM++ \cite{dpvslam}---as well as uncalibrated feed-forward frameworks including VGGT-Long \cite{vggtlong}, VGGT-SLAM~2.0 \cite{vggtslam2}, ABot-Recon \cite{abot}, and $\pi^4$-based VGGT-Long++ \cite{vggtlongpp}. All baselines are executed from their official implementations on the same machine and image sequences; ORB-SLAM3 and ABot-Recon are evaluated both with and without loop closure.

\begin{figure}[t]
\centering
\includegraphics[width=\columnwidth]{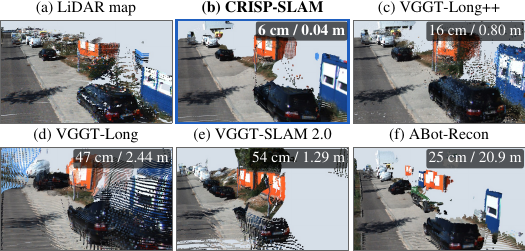}
\caption{Two overlaid passes on KITTI~06; ghosting reflects pass misalignment. Labels show median distance to LiDAR\,/\,offset between passes 12\,m ahead.}
\label{fig:recon}
\end{figure}

\begin{figure*}[t]
\centering
\includegraphics[width=\textwidth]{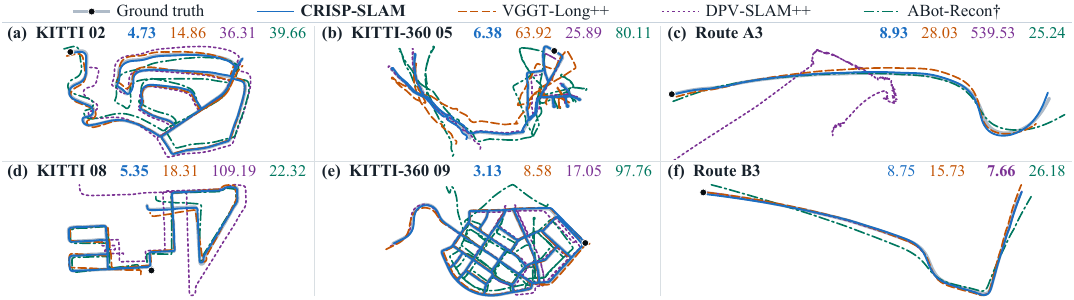}
\caption{Trajectories after $\mathrm{Sim}(3)$ alignment. Numbers: RMSE (m). DPV-SLAM++ partly leaves the frame in (c). Bold: best. $\dagger$: trained on KITTI-360.}
\label{fig:traj}
\end{figure*}

\begin{table}[t]
\centering
\caption{KITTI RMSE (m), 100--800\,m Relative Errors After Global Scale Alignment (\%, deg/100\,m), Speed on KITTI Input Frames, Peak Memory. $\ast$: Factory Intrinsics, Every Second Frame. $\ddagger$: Trained on KITTI-360. Bold: Best Complete System.}
\label{tab:rel}
\footnotesize
\setlength{\tabcolsep}{2.9pt}
\renewcommand{\arraystretch}{.82}
\begin{tabular}{lccccccc}
\toprule
 & & \multicolumn{2}{c}{KITTI} & \multicolumn{2}{c}{KITTI-360} & Speed & GPU\\
\cmidrule(lr){3-4}\cmidrule(lr){5-6}
Method & RMSE & transl. & rot. & transl. & rot. & (fps) & (GB)\\
\midrule
Chained $\pi^4$ & 11.74 & 3.37 & 1.02 & 15.79 & 3.22 & 51.7 & 2.4\\
\midrule
DPVO$^\ast$ \cite{dpvo} & 52.23 & 14.98 & \textbf{0.22} & 7.78 & \textbf{0.16} & \textbf{48.4} & \textbf{3.7}\\
DPV-SLAM++$^\ast$ \cite{dpvslam} & 25.26 & 7.00 & 0.26 & 6.16 & 0.23 & 31.5 & 9.2\\
VGGT-SLAM~2.0 \cite{vggtslam2} & 54.72 & 23.21 & 3.18 & 45.63 & 6.92 & 27.8 & 5.3\\
VGGT-Long \cite{vggtlong} & 24.78 & 9.37 & 1.83 & 42.13 & 3.29 & 6.7 & 10.1\\
ABot-Recon$^\ddagger$ \cite{abot} & 13.52 & 4.50 & 1.21 & 9.59 & 2.54 & 9.7 & 11.0\\
VGGT-Long++ \cite{vggtlongpp} & 7.11 & 3.37 & 0.77 & 5.31 & 1.14 & 12.8 & 13.5\\
CRISP-SLAM & \textbf{2.17} & \textbf{1.23} & 0.23 & \textbf{1.37} & 0.35 & 27.2 & 6.1\\
\bottomrule
\end{tabular}
\end{table}

\begin{table*}[t]
\centering
\caption{Position RMSE (m) on Self-Collected and VBR Driving Routes, Loop Closure Enabled. Ratio: Geometric Mean of CRISP-SLAM\,/\,Method. Bold: Best; Underlined: Second.}
\label{tab:unseen}
\footnotesize
\setlength{\tabcolsep}{3.0pt}
\renewcommand{\arraystretch}{.90}
\begin{tabular}{l*{11}{r}c@{\hspace{8pt}}*{4}{r}c}
\toprule
 & \multicolumn{12}{c}{Self-collected driving routes} & \multicolumn{5}{c}{VBR driving}\\
\cmidrule(lr){2-13}\cmidrule(l){14-18}
 & A1 & A2 & A3 & A4 & A5 & B1 & B2 & B3 & B4 & B5 & B6 & Ratio & cam0 & cam1 & cia0 & cia1 & Ratio\\
\midrule
Length (km) & 1.7 & 14.9 & 2.4 & 9.6 & 1.4 & 1.6 & 8.4 & 2.1 & 1.4 & 1.8 & 9.7 & & 2.7 & 3.0 & 9.0 & 5.2 & \\
VGGT-Long++ & 8.63 & \underline{156.8} & 28.0 & \underline{85.2} & 9.11 & 9.27 & \underline{49.9} & 15.7 & \underline{4.90} & \underline{10.3} & 172.6 & 0.46 & \underline{8.98} & 5.44 & 13.4 & 14.5 & 0.14\\
DPV-SLAM++ & \underline{4.94} & 784.0 & 539.5 & 377.7 & \underline{4.25} & \textbf{2.58} & 322.8 & \textbf{7.66} & 53.5 & 26.9 & 363.3 & 0.21 & 20.5 & \underline{3.60} & 6.98 & \underline{4.64} & 0.20\\
VGGT-Long & 51.8 & 3375.0 & 45.7 & 305.8 & 80.7 & 52.0 & 711.3 & 56.5 & 38.8 & 95.8 & \underline{141.0} & 0.08 & 119.2 & 114.2 & 235.8 & 18.7 & 0.02\\
VGGT-SLAM~2.0 & 135.6 & 352.8 & 108.0 & 524.3 & 109.9 & 49.2 & 427.3 & 207.9 & 80.4 & 46.7 & 358.1 & 0.07 & 34.0 & 23.1 & 16.7 & 40.9 & 0.05\\
ABot-Recon & 20.7 & 312.7 & \underline{25.2} & 312.5 & 20.7 & 18.0 & 231.3 & 26.2 & 6.97 & 12.9 & 295.0 & 0.23 & 10.2 & 4.03 & \underline{4.83} & 6.23 & 0.23\\
CRISP-SLAM & \textbf{4.84} & \textbf{77.5} & \textbf{8.93} & \textbf{36.2} & \textbf{4.21} & \underline{7.81} & \textbf{47.1} & \underline{8.75} & \textbf{4.42} & \textbf{2.65} & \textbf{17.6} &  & \textbf{1.72} & \textbf{1.03} & \textbf{1.37} & \textbf{1.52} & \\
\addlinespace[1pt]
\bottomrule
\end{tabular}
\end{table*}

\subsection{Benchmark and Real-World Localization Performance}
\begin{figure}[t]
\centering
\includegraphics[width=\columnwidth]{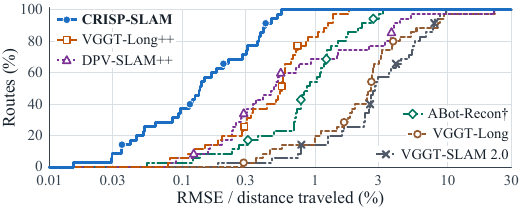}
\caption{Share of the 35 driving routes whose RMSE is at most a given percentage of the distance traveled. $\dagger$: trained on KITTI-360.}
\label{fig:ratios}
\end{figure}

\emph{KITTI.} As shown in the top half of Table~\ref{tab:public} and Fig.~\ref{fig:ratios}, with loop closure enabled and without factory calibration, CRISP-SLAM achieves the lowest RMSE on all 11 sequences with a 2.17\,m mean error, outperforming the strongest competing baseline by 69\% and surpassing every calibrated geometric and uncalibrated feed-forward method. Without loop closure, our online trajectory ranks first on 10 of 11 sequences with a 5.48\,m mean error. On sequence~08, which contains only reverse-direction revisits without loop closures, CRISP-SLAM attains an RMSE of 5.35\,m. Fig.~\ref{fig:recon} compares dense point clouds overlaid across two passes of a revisited street on KITTI~06: CRISP-SLAM produces sharp, ghost-free geometry and achieves the highest revisit alignment accuracy among all evaluated methods, with a 0.04\,m pass offset on the displayed street and a 0.09\,m median offset across all revisits of sequence~06.\looseness=-1

\emph{KITTI-360.} On the longer routes in the bottom half of Table~\ref{tab:public}, CRISP-SLAM attains the lowest RMSE across all 9 sequences with an 8.62\,m mean error, cutting error by 74\% relative to calibrated DPV-SLAM++ and by a wide margin over all feed-forward baselines. On this kilometer-scale benchmark, calibrated ORB-SLAM3 and LDSO fail to complete multiple sequences, while feed-forward methods accumulate tens to hundreds of meters of drift. Without loop closure, our online mode remains best on 8 of 9 sequences with a 17.90\,m mean error.\looseness=-1

\emph{Self-collected driving routes and VBR.} As summarized in Table~\ref{tab:unseen}, Fig.~\ref{fig:traj}, and Fig.~\ref{fig:ratios}, CRISP-SLAM achieves the lowest RMSE on 9 of the 11 self-collected routes, reducing geometric-mean error by 54\% to 93\% relative to competing baselines with especially large gains on high-speed multi-lane motorways such as B6. Even with calibrated intrinsics, ORB-SLAM3 fails to complete most self-collected routes. On the loop-rich VBR driving sequences, CRISP-SLAM reaches 1.03--1.72\,m RMSE across all four routes, reducing geometric-mean error by 77\% to 98\% compared with prior methods.\looseness=-1

\begin{figure*}[t]
\centering
\includegraphics[width=\textwidth]{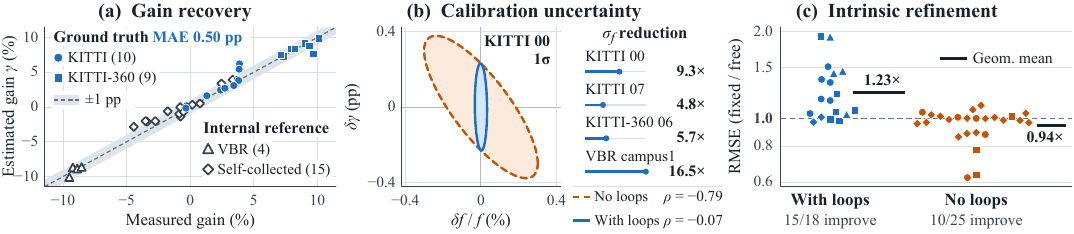}
\caption{(a) Estimated versus measured rotation gain. (b) $1\sigma$ uncertainty of focal length and gain without priors. (c) RMSE ratio of fixed over always-refined $\ka$ across 43 routes.}
\label{fig:analysis}
\end{figure*}

\emph{Relative accuracy and computational efficiency.} Table~\ref{tab:rel} compares 100--800\,m relative accuracy and efficiency on one RTX~4090 GPU with 13 CPU cores. CRISP-SLAM achieves the lowest relative translation error on both KITTI and KITTI-360 while matching calibrated DPVO and DPV-SLAM++ in relative rotation accuracy. Benefiting from frozen-backbone inference without test-time adaptation, GPU-accelerated optical-flow tracking, sparse five-frame keyframes, and the analytic intrinsic Jacobian \eqref{eq:sens}, the full system runs at 27.2\,fps with 6.1\,GB peak GPU memory---over twice the speed of VGGT-Long++ at less than half its memory---and runs $3$--$4\times$ faster than VGGT-Long and ABot-Recon. Although DPVO and VGGT-SLAM~2.0 use less memory, their KITTI trajectory errors are more than $24\times$ higher. In online mode with loop closure enabled, CRISP-SLAM averages 4.51\,m on KITTI and 15.23\,m on KITTI-360, compared with 19.86\,m and 55.14\,m for online VGGT-Long++.\looseness=-1

\subsection{Calibration and Observability Analysis}\label{sec:cal}
In kilometer-scale driving localization, orientation drift inherently dominates global position error: eliminating front-end rotational error alone reduces mean position error by 62\% on KITTI and 93\% on KITTI-360. Fig.~\ref{fig:analysis}(a) plots the rotational gain across 38 turning routes, excluding five nearly straight segments. Measured gains span $-0.3\%$ to $+10.1\%$ against ground truth on KITTI and KITTI-360, and $-9.5\%$ to $+3.3\%$ relative to final rotations on VBR and self-collected routes. The unified factor graph recovers $\gamma$ to within 0.53 percentage points MAE on KITTI and 0.48 percentage points on KITTI-360, with the largest residual on low-curvature motorway KITTI~01. Because the neural rotation gain varies widely across driving environments and camera setups (spanning $-9.5\%$ to $+10.1\%$ across the four suites), online joint estimation is far more effective than any fixed constant correction.\looseness=-1

Fig.~\ref{fig:analysis}(b) confirms the observability analysis in Section~\ref{sec:graph} on KITTI~00: without loop closures, focal length $f$ and gain $\gamma$ remain strongly coupled at $\rho=-0.79$, whereas loop closures collapse the correlation to $\rho=-0.07$ and shrink $\sigma_f/f$ by $9.3\times$ from 0.301\% to 0.032\%. Fig.~\ref{fig:analysis}(c) further confirms the benefit of our loop-information criterion \eqref{eq:obs} across all 43 routes: refining $\ka$ lowers error on 15 of 18 loop-closing routes with a 1.23 geometric-mean ratio, whereas always refining $\ka$ on open-loop routes degrades overall accuracy with a 0.94 ratio. Across benchmarks, self-calibrated focal lengths agree with nominal factory values to within 0.99\% on KITTI and 0.41\% on KITTI-360, and within 2.3\% of calibrated intrinsics on self-collected routes, matching pre-calibrated localization accuracy in Table~\ref{tab:abl} \cite{recalib}.

\begin{table}[t]
\centering
\caption{Ablations. KITTI and KITTI-360: Mean RMSE (m). Self-Collected and VBR: Geometric-Mean Error Ratio to the Full System (Bold: Reference).}
\label{tab:abl}
\footnotesize
\setlength{\tabcolsep}{2.7pt}
\renewcommand{\arraystretch}{.86}
\begin{tabular}{lrrrr}
\toprule
 & KITTI & KITTI-360 & Self-coll. & VBR\\
\midrule
\multicolumn{5}{l}{\emph{Progressive build-up} ($\gamma=0$, $\ka=\ka_0$ until the last row)}\\
Chained $\pi^4$ (our scale head) & 11.82 & 138.54 & 2.79 & 88.0\\
\quad + scale constraints & 11.34 & 138.49 & 2.76 & 88.3\\
\quad + rotation consensus & 4.48 & 13.47 & 1.12 & 13.7\\
\quad + loop closures & 2.32 & 9.67 & 1.00 & 1.39\\
\quad + joint self-calibration = \textbf{Full} & \textbf{2.17} & \textbf{8.62} & \textbf{1.00} & \textbf{1.00}\\
\midrule
\multicolumn{5}{l}{\emph{Key component ablations}}\\
Without rotation consensus & 7.32 & 52.17 & 2.14 & 1.71\\
Without parallax filtering & 2.33 & 8.83 & 1.29 & 0.94\\
Without cross-check \eqref{eq:crosscheck} & 2.17 & 9.12 & 1.44 & 1.00\\
Fixed $\gamma=0$ & 2.19 & 14.62 & 1.00 & 1.01\\
Always refining $\ka$ & 2.46 & 10.28 & 1.01 & 1.00\\
Without scale constraints & 3.15 & 11.97 & 1.13 & 1.56\\
Released scale head & 5.92 & 24.91 & 1.65 & 2.51\\
Without stabilization offset & 7.76 & 8.78 & 1.15 & 1.18\\
Fixed calibrated intrinsics & 2.91 & 8.35 & 1.02 & 3.67\\
$\pi^3$ backbone \cite{pi3} & 3.68 & 11.8 & 1.47 & 1.28\\
\bottomrule
\end{tabular}
\end{table}

\subsection{Ablation Study}\label{sec:ablation}
\emph{Rotation consensus.} Table~\ref{tab:abl} shows that rotation consensus drives the largest accuracy gain across all four driving suites: chaining $\pi^4$ poses with scale constraints alone still suffers large rotational drift, whereas adding rotation consensus cuts KITTI-360 error from 138.49\,m to 13.47\,m. Conversely, removing rotation consensus degrades KITTI-360 to 52.17\,m and raises the self-collected error ratio to 2.14. Under dense motorway traffic, depth-parallax filtering \eqref{eq:static} and the cross-check safeguard \eqref{eq:crosscheck} remain critical: on route~B6, omitting parallax filtering raises RMSE from 17.6\,m to 70.0\,m, while omitting \eqref{eq:crosscheck} causes a 386\,m failure.

\emph{Joint self-calibration.} Conditioning intrinsic updates on loop observability \eqref{eq:obs} yields substantial gains on loop-rich VBR while preventing open-loop focal drift on KITTI and KITTI-360 (always refining $\ka$ degrades both to 2.46\,m and 10.28\,m). Fixing $\gamma=0$ while optimizing $\ka$ severely degrades KITTI-360---most visibly on sequence~05, where error jumps from 6.38\,m to 53.8\,m as focal length absorbs the neural rotation bias.\looseness=-1

\emph{Scale constraints, priors, and backbone generality.} Removing geometric scale constraints degrades accuracy across all four benchmarks (raising KITTI to 3.15\,m, KITTI-360 to 11.97\,m, and VBR to 1.56$\times$). Reverting to the released scale head increases errors across every suite, and removing the high-speed stabilization offset causes motorway translation collapse on KITTI~01 (64.3\,m) and B1 (40.5\,m). Finally, replacing $\pi^4$ with the older $\pi^3$ backbone \cite{pi3} preserves strong calibration-free localization across all four suites, confirming the generality of the framework.\looseness=-1

\section{Conclusion}\label{sec:conclusion}
CRISP-SLAM is a calibration-free monocular SLAM framework for kilometer-scale driving that jointly estimates trajectory, shared camera intrinsics, and systematic network rotation bias. By integrating depth-guided static parallax filtering, three-stream rotation consensus, and loop-aware factor-graph self-calibration, CRISP-SLAM mitigates both feed-forward rotational drift and multi-view sensitivity to moving traffic and unknown calibration. Across about 160\,km of public benchmarks and real-world driving routes with one fixed parameter set, it achieves 2.17\,m mean RMSE on KITTI and 8.62\,m on KITTI-360 while running at 27.2\,fps with 6.1\,GB peak GPU memory. Future work will address high-speed absolute metric scale stabilization, straight-road intrinsic observability, and reverse-direction loop closure.\looseness=-1

{\def\IEEEbibitemsep{1.2pt plus 0.5pt}\linespread{0.96}\selectfont
\bibliographystyle{IEEEtran}
\bibliography{refs}}
\end{document}